\pdfoutput=1
\documentclass[11pt]{article}

\usepackage[preprint]{acl}

\usepackage{times}
\usepackage{latexsym}
\usepackage[T1]{fontenc}
\usepackage[utf8]{inputenc}
\usepackage{microtype}
\usepackage{inconsolata}
\usepackage{graphicx}
\usepackage{booktabs}
\usepackage{multirow}
\usepackage{xcolor}
\usepackage{pifont}
\usepackage{enumitem}
\usepackage{tikz}
\usetikzlibrary{positioning,arrows.meta,calc}
\usepackage[most]{tcolorbox}
\usepackage{comment}
\usepackage{fontawesome5}

\definecolor{tfplum}{HTML}{5F264A}
\definecolor{tfplumtint}{HTML}{F3EAEF}
\newtcolorbox{tfbox}[1]{%
  enhanced, sharp corners, colback=tfplumtint, colframe=tfplum,
  boxrule=0pt, toprule=2.4pt, leftrule=0pt, rightrule=0pt, bottomrule=0pt,
  left=5pt, right=5pt, top=3pt, bottom=4pt, before skip=0pt, after skip=0pt,
  fontupper=\small, title={#1}, fonttitle=\bfseries\small, coltitle=black,
  colbacktitle=tfplumtint, titlerule=0pt, toptitle=3pt, bottomtitle=0pt}

\newcommand{\yes}{\ding{51}}
\newcommand{\cav}{\ding{51}\rlap{$^{\ast}$}}
\newcommand{\no}{\textendash}
\newcommand{\tf}{TraceForge}
\makeatletter\g@addto@macro{\UrlBreaks}{\do\/\do\.\do\-}\makeatother

\title{What questions can your data answer? Evidence-Grounded Question-Answer Datasets from Process Records}

\author{
  Ashraf Abdul-Muumin\textsuperscript{1},
  Himanshu Tripathi\textsuperscript{1},
  Aniruddha Chattopadhyay\textsuperscript{2}, \\
  \textbf{Md Erfan\textsuperscript{1},
  Ahmed Ryan\textsuperscript{1},
  Yuxin Zi\textsuperscript{3},
  Baaba-Yakuub Abdul-Muumin\textsuperscript{4},} \\
  \textbf{Noorbakhsh Amiri Golilarz\textsuperscript{1},
  Md Rayhanur Rahman\textsuperscript{1},
  Kaushik Roy\textsuperscript{1}\thanks{\ Corresponding author.}} \\
  \textsuperscript{1}University of Alabama \quad
  \textsuperscript{2}PVX Partners \quad
  \textsuperscript{3}HPE Labs \quad
  \textsuperscript{4}Independent Researcher \\
  \texttt{\{aashraf,htripathi\}@crimson.ua.edu}, \texttt{kroy2@ua.edu}, \\
  \texttt{studyaniruddha@gmail.com}, \texttt{baabayakuub@gmail.com}}

\begin{document}
\maketitle

\begin{abstract}
Researchers evaluating temporal reasoning in language models build benchmarks from simulations, system logs, and reports -- \textit{process records}, yet often lack clarity on what insights can be derived from such data. Specifically, there is lack of clarity on the types of questions that the underlying records can verify or contain enough context to answer. We introduce TraceForge, a python library and web application for building and auditing verifiable question-answer sets anchored around events in process record data. TraceForge drafts a compact plan for reading a variety of data files. Deterministic code executes the relevant event data extraction while recording exact evidence sources. Rule-based checks then evaluate which of five question types each record supports -- Direct, Predictive, Counterfactual, Explanatory, and Clarification. TraceForge routes all the steps through human review stages before finally crafting the question and answer sets. We demonstrate TraceForge on process records from four domains -- Cyber threat intelligence reports, Unitree H2 humanoid robot event logs, MuJoCo simulation trajectories, and healthcare records from simulated type 1 diabetes patients. We provide comprehensive domain expert acceptance analysis across acceptance, rejection, evidence validity, and reasons for acceptance or rejection across different model families and experimental settings. We release the code, documentation, question answer sets, and human review results.

\vspace{0.4em}
\noindent{\small
\makebox[1.2em][l]{\textcolor{tfplum}{\faGlobe}}\textbf{Live system:} \href{https://traceforge.live}{\texttt{traceforge.live}} \\
\makebox[1.2em][l]{\textcolor{tfplum}{\faGithub}}\textbf{Code:} \href{https://github.com/chirix33/traceforge}{\texttt{github.com/chirix33/traceforge}}\par}
\end{abstract}

\section{Introduction}\label{sec:intro}
\begin{figure*}[!htb]
    \centering
    \includegraphics[width=\linewidth]{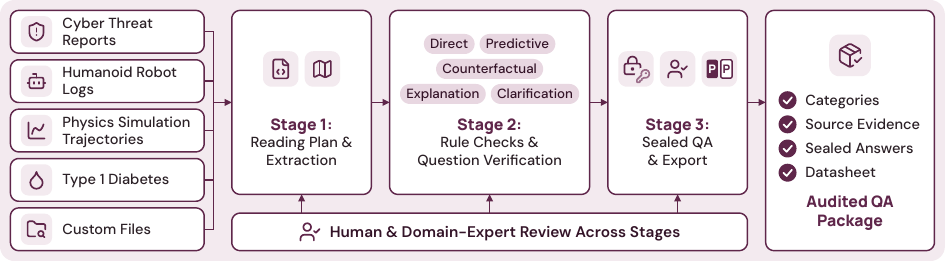}
    \caption{TraceForge workflow over process records across four domains, showing structured reading via a model-generated plan, rule-based checks across five question categories with provenance and verification traces, evidence-grounded QA generation, and human or domain-expert review across all three stages.}
    \label{fig:overview}
\end{figure*}

A lot of real world data is contained in \textit{process records} such as simulations, logs, and reports gathered using data collection software that simply records raw data as the process occurs. Often times stakeholders need to make sense of this raw data. To derive meaningful insights from such data, stakeholders often need to know \textbf{what questions the data can actually answer?} Accomplishing this manually comprehensively and verifiably is prohibitively time consuming \citep{arora2023evaporate,gebru2021datasheets}, and moreover, due to the labor-intensive nature of the task, can result in errors born of human factors such as fatigue \citep{tan-etal-2024-large,zheng2023judging}. To address these issues, we explore AI assisted question answer (QA) generation, grounded in verifiable evidence from the source records in the process record data. We introduce TraceForge, a Python library and an interactive web application that helps construct a process record-based QA dataset centered on revealing what the dataset of process records can answer, and the evidence contained in the data to support the answers. TraceForge guides the user through three stages - 1) A user supplied language model generated plan for reading the user's raw process record data in structured form, 2) structure-driven rule-based generation of supported question categories from among - Direct, Predictive, Counterfactual, Explanation, and Clarification, with rationale, verification traces, and provenance as evidence, followed by 3) QA generation based on the evidence gathered. All three stages involve human review, where the review is performed either by the system user or a domain expert. In the demonstration, users can track TraceForge's execution through four pre-loaded process record datasets from four domains - Cyber threat intelligence reports \citep{rahman2024chronocti,strom2018mitre}, humanoid robot event logs, MuJoCo simulation trajectories \citep{todorov2012mujoco}, and type 1 diabetes patient records \citep{xie2018simglucose,kovatchev2009uvapadova}, or supply their own process record data. Figure \ref{fig:overview} shows an overview of the TraceForge application workflow.

\section{Related Work}

\paragraph{Annotation tools.}
Tools such as brat \citep{stenetorp-etal-2012-brat}, INCEpTION \citep{klie-etal-2018-inception}, doccano \citep{nakayama2018doccano}, Label Studio \citep{tkachenko2020labelstudio} and POTATO \citep{pei-etal-2022-potato} support human annotation in a known format, mostly text, and some suggested labels from a model. \tf{} starts earlier, with working out how files it has not seen are laid out, and its output is a question with an answer drawn from the data rather than a label on a span.

\paragraph{Building question sets with code and review.}
Language models label data cheaply \citep{wang-etal-2021-want-reduce,ding-etal-2023-gpt,gilardi2023chatgpt} and generate whole training sets \citep{wang-etal-2023-self-instruct,tan-etal-2024-large}. Closest to \tf{} are systems that build questions with code. SimPhysQA \citep{simphysqa2026}, the source of our physics data, does this for physics simulations with fixed data layout and schemas. TS-Skill's SKEvol \citep{han2026tsskill} generates time-series questions, builds their answers with metadata and code, verifies them against the signal, and curates them with people. Such systems target narrow domain benchmarks whose layout and question types are fixed in advance. \tf{} starts from files it has not seen, checks what questions the process records actually support, with refusal rationale and source evidence, before generating QA pairs.

\paragraph{Reading and documenting data.}
The reading plan plays the role of a data-mapping language such as RML \citep{dimou2014rml}, but the model drafts it and the user approves it. Having a model read every document is accurate but costly, and model-written extraction code is cheap but less accurate \citep{arora2023evaporate}; a reading plan stays compact, runs in deterministic code, and remains human-readable. Every package carries a datasheet \citep{gebru2021datasheets}. Table~\ref{tab:compare} summarises the comparison.

\begin{table}[!htb]
\centering
\small
\setlength{\tabcolsep}{2pt}
\begin{tabular}{@{}lccccc@{}}
\toprule
 & Labels & Series & New & Checks & Holds \\
 & by & and logs & layout & support & answers \\
\midrule
brat & P & \no & \no & \no & \no \\
INCEpTION & P+M & \no & \no & \no & \no \\
Label Studio & P+M & \yes & \no & \no & \no \\
LLM generation & M & \yes & \no & \no & \no \\
SimPhysQA & M+C & \yes & \no & \yes & \yes \\
\tf{} & M+C+P & \yes & \yes & \yes & \yes \\
\bottomrule
\end{tabular}
\caption{Comparison with existing tools. \emph{Labels by}: people (P), a model (M), code (C). \emph{Series and logs}: handles time series and event logs, not only text. \emph{New layout}: reads an unseen file layout without hand-written code. \emph{Checks support}: decides which question types the data supports. \emph{Holds answers}: hides answers from any model that writes text. \emph{LLM generation}: a model prompted to write questions.}
\label{tab:compare}
\end{table}

\section{Detailed Application Workflow}
\label{sec:workflow}

\begin{figure*}[!htb]
\centering
\includegraphics[width=\linewidth]{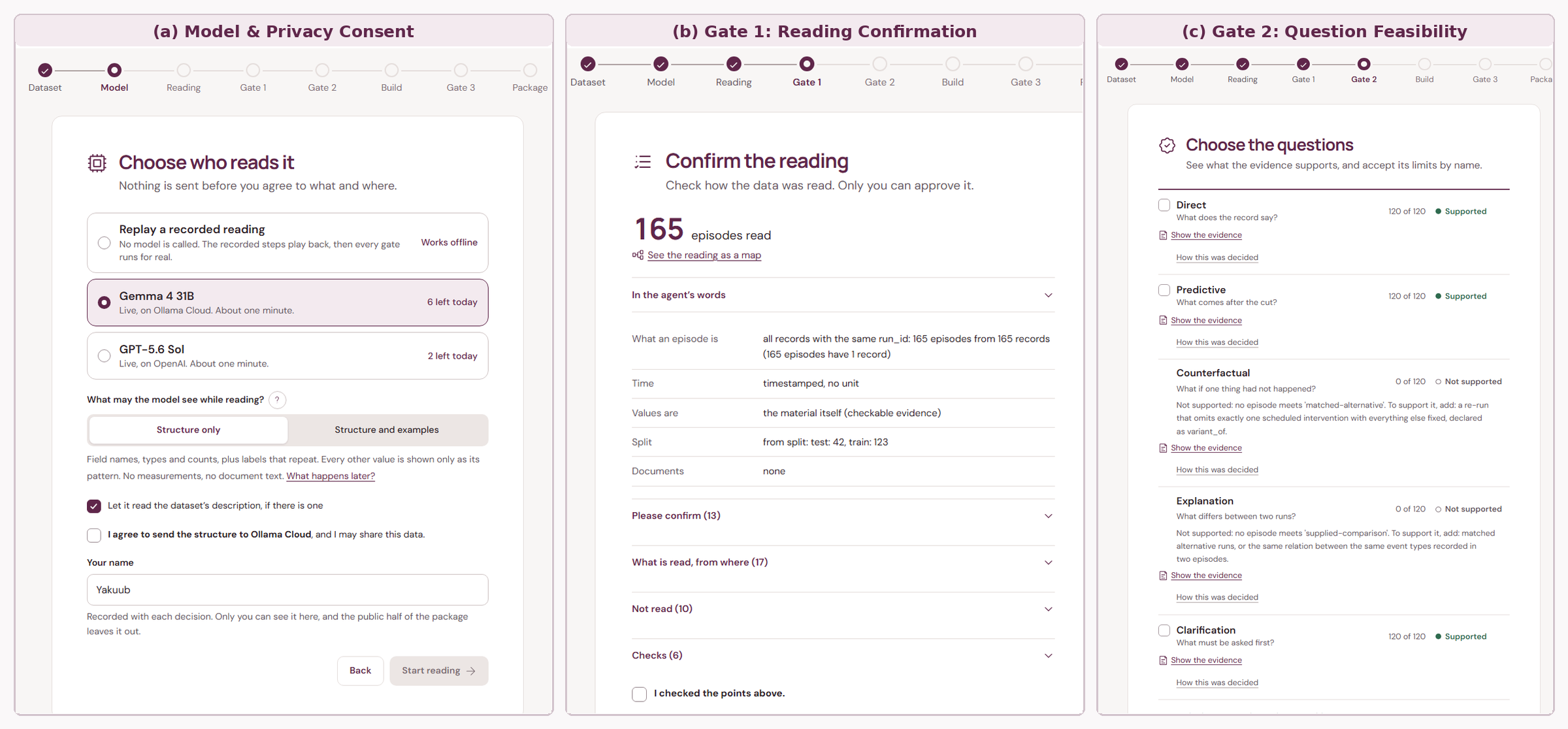}
\caption{Setup, reading, and question-check screens: \textbf{(a)}~choosing a model and data-sharing limits; \textbf{(b)}~Gate~1 reading check with episode rules, read or skipped fields, and checks; and \textbf{(c)}~Gate~2 checks showing supported question types, what is missing when a type is not supported, and evidence links.}
\label{fig:ui_stage12}
\end{figure*}

\begin{figure*}[!htb]
\centering
\includegraphics[width=\linewidth]{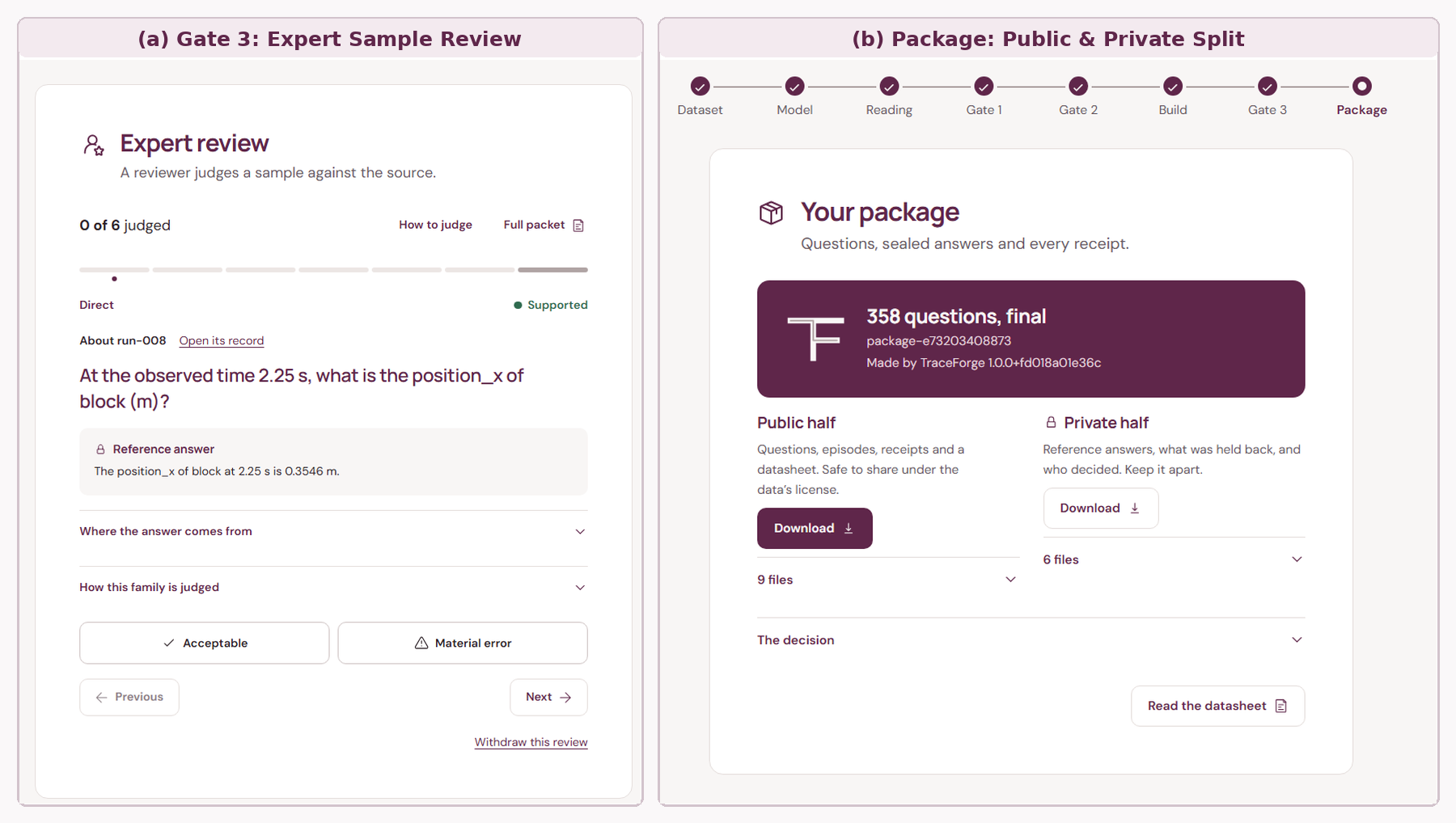}
\caption{Review and export screens: \textbf{(a)}~Gate~3 review of a sampled item with its sealed reference answer and link back to the record; and \textbf{(b)}~Package export splitting public questions and the datasheet from private sealed answers.}
\label{fig:ui_stage3}
\end{figure*}

TraceForge walks users through an eight-step flow -- Dataset, Model, Reading, Gate~1, Gate~2, Build, Gate~3, and Package, that puts the three stages from Section~\ref{sec:intro} into practice. Each step pairs automated work with a human check so the user or a domain expert can verify the structure, question support, and evidence before release (Figures~\ref{fig:ui_stage12} and~\ref{fig:ui_stage3}).

\paragraph{Dataset selection, model setup, and consent.}
Users start by picking one of the four built-in process record datasets -- cyber threat intelligence reports, humanoid robot event logs, MuJoCo simulation trajectories, or type~1 diabetes patient records, or by uploading their own files. On the \emph{Model} screen (Figure~\ref{fig:ui_stage12}a), they can replay a previously saved reading offline without calling a live model, still running every gate, or pick a live model. Controls let them limit what the model sees during reading (\emph{Structure only}, meaning field names, types, counts, and value patterns with no measurements or document text, versus \emph{Structure and examples}), ask for consent before sending schema details, and save the reviewer's name with each decision while leaving it out of public exports.

\paragraph{Stage 1: Structured reading and Gate~1 review.}
During \emph{Reading}, the chosen model looks over the tables and fields to draft a short reading plan while showing what it finds step by step (\emph{``What it saw''}). Code then runs that plan to pull out episodes, timestamps, entities, readings, events, and matched re-runs, keeping links back to the source files. At \emph{Gate~1} (Figure~\ref{fig:ui_stage12}b), users check a summary card, covering how episodes are grouped, time units, data splits, which fields were read or skipped, and automated checks, or view the reading as a map (Appendix~\ref{app:screens}, Figure~\ref{fig:reading_map}). If anything looks wrong, they can edit the plan in a form or as JSON and re-run the reading code with no model call before approving Gate~1.

\paragraph{Stage 2: Rule-based question categories and Gate~2 review.}
At \emph{Gate~2} (Figure~\ref{fig:ui_stage12}c), rules check which of the five question types -- \emph{Direct}, \emph{Predictive}, \emph{Counterfactual}, \emph{Explanation}, and \emph{Clarification}, the extracted data supports. For each type, the screen shows how many episodes support it, states the rule used (\emph{``How this was decided''}), and explains what is missing when a type is not supported (for example, needing a matched re-run that leaves out one scheduled step for \emph{Counterfactual}). Users can open \emph{``Show the evidence''} to check exact file and field paths and per-episode fact counts before picking supported types to build.

\paragraph{Stage 3: Evidence-grounded QA build, Gate~3 audit, and package export.}
During \emph{Build}, TraceForge sets aside the answers and writes questions from the verified source facts. At \emph{Gate~3} (Figure~\ref{fig:ui_stage3}a), users either review a sampled set themselves or create a private link for an outside expert, who checks each item against its held-back answer and source record (\emph{Acceptable} or \emph{Material error}). The \emph{Package} screen (Figure~\ref{fig:ui_stage3}b) splits the download into a \emph{Public half} -- questions, episodes, check receipts, and a datasheet, and a \emph{Private half} -- held-back answers, withheld data, and review decisions, to keep test answers from leaking.

\section{Evaluation and Domain-Expert Analysis}
\label{sec:eval}

We test TraceForge across six datasets from four process domains that differ in structure, time representation, and re-run availability: \emph{Physics} (three splits from SimPhysQA \citep{simphysqa2026}: 2 example runs, 8 matched pairs, and the 197-run robot-arm test split), \emph{Cybersecurity} (94 public threat reports in ChronoCTI \citep{rahman2024chronocti,strom2018mitre} with ordered attacker actions but no clock), \emph{Health} (30 simulated type~1 diabetes patients over two days in simglucose \citep{xie2018simglucose,kovatchev2009uvapadova}, each re-run once without lunch and once without its insulin dose), and \emph{Robot} (120 pick-and-place event logs generated with a Unitree~H2 humanoid in MuJoCo \citep{todorov2012mujoco}, 45 of them re-run without a wrist push). None had a built-in reader beforehand.

\paragraph{Question types and answer sealing.}
Each dataset maps into episodes -- one recorded run or threat report, holding entities, timestamps or event order, readings, events, outcomes, and any matched re-run with one scheduled action left out. On a robot run where a push on the wrist at 2.68\,s makes a block slip, \emph{Direct} asks a fact from the visible part, \emph{Predictive} cuts the run and asks what event comes next (such as the slip and fall at 2.721\,s), \emph{Counterfactual} asks what would happen without the push using the matched re-run, \emph{Explanation} compares two matching runs or reports on what changes and stays the same without asking why, and \emph{Clarification} leaves out a detail (such as which object or time) only when at least two valid completions differ in answer. Before any text is written, TraceForge sets answers aside past a cutoff, hashes the held-back part so it cannot change later, checks optional descriptions so numbers match cited facts and order words match recorded order, and checks that no question reveals another question's answer.

\paragraph{Gate~1 reading across models and settings.}
We ran 198 reading trials across three model families -- OpenAI GPT-5.6~Sol (low reasoning effort), Gemma~4~31B on Ollama Cloud (reasoning on), and local Qwen3.6~27B (temperature~0, reasoning off and on), varying what the model could see (\emph{Structure only}, \emph{Structure and examples}, and \emph{Structure only} plus a brief owner description) as well as three instruction rewordings\footnote{The prompts TraceForge sends to models, the three rewordings, and the instructions given to the model judges are available at \href{https://traceforge.live/evaluation}{\texttt{traceforge.live/evaluation}}.} (Table~\ref{tab:reading}; per-dataset and rewording details in Appendix~\ref{app:reading}). A run is counted right when both its five question-type verdicts and its extracted episodes match a hand-written reference reader. As read, 87 of 198 runs matched the reference reader, rising to 154 after applying up to five standard Gate~1 plan edits (such as grouping records by run ID or skipping stored answer fields). Every wrong verdict in a finished run ruled out or weakened a type the data supports, and none claimed a type the data does not support. Stronger models were far less sensitive to instruction wording (93--100\% right verdicts for GPT-5.6~Sol vs.\ 67--83\% for Gemma and 50--83\% for Qwen off). Turning Qwen's reasoning on raised its structure-only accuracy from 50\% to 93\%, but took 30--40~minutes per run compared to about one minute and a median of \$0.46 for GPT-5.6~Sol.

\begin{table}[t]
\centering
\small
\setlength{\tabcolsep}{4pt}
\begin{tabular}{@{}lrrrr@{}}
\toprule
Model & Runs & Finished & Right & Right after \\
 & & & as read & Gate~1 edits \\
\midrule
GPT-5.6 Sol & 72 & 72 & 41 & 67 \\
Gemma 4 31B & 72 & 60 & 22 & 50 \\
Qwen3.6 27B (off) & 36 & 7 & 15 & 24 \\
Qwen3.6 27B (on) & 18 & 14 & 9 & 13 \\
\midrule
All & 198 & 153 & 87 & 154 \\
\bottomrule
\end{tabular}
\caption{Structured reading accuracy across 198 runs on unseen datasets. \emph{Right}: all five Gate~2 verdicts and extracted episodes match the hand-written reference reader (unfinished runs scored on their best draft). \emph{After Gate~1 edits}: upper bound after scripted user edits at Gate~1.}
\label{tab:reading}
\end{table}

\paragraph{Gate~2 question support across datasets.}
Rule checks separate supported question types from unsupported ones based on what appears in the data (Table~\ref{tab:verdicts}). The three simulated domains support all five question types, with caveats where a dataset lacks an explicit cutoff (H2 log) or where re-runs stop earlier than the original trace (Physics matched pairs). ChronoCTI supports four types: because no threat report has a matched re-run, counterfactual questions are rejected across the entire dataset, and predictive questions apply only to the 42 of 94 reports whose action order forms a single sequence. From the approved readings, TraceForge built 330 questions across the four domains: 40 from the 8 physics matched pairs, 78 from 20 robot runs, 150 from 30 simulated patients, and 62 from 20 threat reports.

\begin{table}[!htb]
\centering
\small
\setlength{\tabcolsep}{4.5pt}
\begin{tabular}{@{}llccccc@{}}
\toprule
Domain & Dataset & D & P & C & E & Cl \\
\midrule
\multirow{3}{*}{Physics} & examples (2) & \yes & \yes & \no & \no & \yes \\
 & arm test (197) & \yes & \yes & \no & \no & \yes \\
 & matched pairs (8) & \yes & \yes & \cav & \yes & \yes \\
Cyber & ChronoCTI (94) & \cav & \cav & \no & \cav & \cav \\
Health & simglucose (30) & \yes & \yes & \yes & \yes & \yes \\
Robot & H2 log (120) & \yes & \cav & \yes & \yes & \yes \\
\bottomrule
\end{tabular}
\caption{Gate~2 rule verdicts across six datasets (base episode counts in parentheses, excluding re-runs): Direct (D), Predictive (P), Counterfactual (C), Explanation (E), and Clarification (Cl). \yes: supported; \cav: supported with caveats; \no: not supported.}
\label{tab:verdicts}
\end{table}

\paragraph{Domain-expert review and model judges at Gate~3.}
To check whether generated questions and held-back answers hold up under close inspection, domain experts reviewed 178 sampled items at Gate~3 (40 ChronoCTI, 48 Unitree~H2, 40 MuJoCo, and 50 simglucose) against the source records, labeling each item as \emph{Acceptable} or \emph{Material error} (Table~\ref{tab:gate3}). Reviewers accepted 91.6\% (163 of 178) overall: all 90 physics and health items, 40 of 48 robot items, and 33 of 40 ChronoCTI items. Fourteen of the 15 material errors came from two question types. Eight of nine robot explanation items had a correct answer but showed only one reading of a re-run while claiming agreement across 33 readings, and six of ten ChronoCTI predictive items were rejected (two for insufficient evidence, two for a wrong reference answer, and two for a misread source). Gate~3 held back both types while releasing the remaining categories, and no reviewer flagged a held-back answer exposed inside a question.

\begin{table}[t]
\centering
\small
\setlength{\tabcolsep}{3pt}
\begin{tabular}{@{}lrrrr@{}}
\toprule
 & Physics & Cyber & Health & Robot \\
\midrule
Questions judged & 40 & 40 & 50 & 48 \\
Accepted by expert & 40 & 33 & 50 & 40 \\
Model judges agree & 76--88\% & 53--81\% & 78--96\% & 65--88\% \\
Majority agrees & 82\% & 67\% & 91\% & 86\% \\
\bottomrule
\end{tabular}
\caption{Expert and model-judge review at Gate~3 across 178 sampled items. \emph{Model judges agree}: range of per-model agreement with the human expert across GPT-5.6~Sol, Gemma~4~31B, and Qwen3.6~27B (reasoning off), evaluated on the 168, 114, and 140 items each model judged. \emph{Majority}: agreement of two or more models.}
\label{tab:gate3}
\end{table}

We also tested how well the same three models can act as Gate~3 judges \citep{zheng2023judging} using the expert rubric and evidence without seeing the expert verdicts (Table~\ref{tab:gate3}). Overall agreement with human experts across judged items ranged from 69\% (GPT-5.6~Sol) to 89\% (Qwen3.6~27B, reasoning off). Of the 86 total disagreements, 74 were cases where a model flagged an error that the expert did not, whereas in 12 cases a model passed an item the expert rejected (9 on ChronoCTI). Model judges therefore act as conservative pre-screeners rather than replacements for domain experts.

\paragraph{Description checks and end-to-end runs.}
When enabled, TraceForge can also write a short plain-language summary of each episode's visible part before building questions, checking every sentence so numbers match cited facts and ordering words match recorded order (allowing one repair if a check fails). Across 70 test episodes per model starting from the hand-written readings (excluding simglucose patient-days, which hold roughly 700 time steps per day and exceed a single reply), the checker accepted 70 descriptions from GPT-5.6~Sol (6 after one repair), 61 from Gemma~4~31B (12 after one repair), and 60 from Qwen3.6~27B with reasoning off (19 after one repair). Most rejected sentences came from threat reports where sentences were too long for the checker. On 20 sampled ChronoCTI reports (752 facts), the three models linked 604, 664, and 695 facts to supporting sentences, with 37--51\% overlap between any two models.

\paragraph{Takeaways across domains.}
Comparing the four domains shows why explicit checks and gates matter in practice. Structured logs and simulation runs with explicit IDs, timestamps, or matched re-runs map cleanly into episodes and support richer question types, whereas narrative threat reports lack clocks, often have ambiguous action order, and need closer checks on episode cutoffs and evidence coverage. Holding back answers until build time, routing questionable items through Gate~3 review, and splitting exports into public and private halves keep benchmark construction auditable without exposing test answers.

\paragraph{Failure modes and Gate~1 fixes.}
Most initial reading misses fell into two clear patterns that Gate~1 cards surface: treating individual records as separate episodes rather than grouping records from the same run, or reading stored reference answers as episode outcomes. Across the 17 finished runs with a wrong verdict, every mistake ruled out or weakened a question type that the data actually supports; none falsely claimed support for an unsupported type. Nine runs read the robot wrist push without its timestamp so re-runs could not be matched, five Gemma runs on the health data treated a dose-to-meal link as simultaneous timing, and three runs lost reading time steps. Standard Gate~1 plan edits -- such as grouping by run ID or ignoring stored answer fields, resolved most of these issues without calling a live model again.

\paragraph{Pre-screening with model judges.}
As Gate~3 judges, models flagged errors far more often than human experts -- accounting for 74 of the 86 disagreements, while passing 12 items that experts rejected (9 of them on ChronoCTI). Because model judges catch many candidate issues on their own but still miss domain-specific nuances or pass occasional flawed items, they work best as a pre-screening filter that narrows what a human expert checks rather than a substitute for domain review.

\section{Conclusion}
\label{sec:conclusion}

\tf{} helps users see what questions process records can actually support before building a benchmark, and pairs automated checks with human and domain-expert review at every stage. By keeping reading plans compact and separate from model prose, holding back answers until build time, and splitting public and private exports, \tf{} makes event-grounded question sets easier to audit and harder to leak.

\section*{Limitations}

While ChronoCTI uses real-world threat reports, the physics, health, and robot benchmarks rely on simulations for safe, controlled re-runs, with one domain expert per domain and built-in self-review checks when outside experts are unavailable. Formal user-study timing, clinical cohorts, full contact physics, and downstream training gains remain natural next steps.

\section*{Ethics Statement}

All evaluated datasets use simulated or public records rather than real patient data. \tf{} requires explicit consent and visibility controls before sending schema details to external models, supports local execution, deletes live uploads after 24~hours, and surfaces data gaps and biases through support reports and datasheets.

\section*{Acknowledgements}

This work was supported by startup funding from Dr.~Kaushik Roy at the University of Alabama. Any opinions, findings, and results expressed in this paper are those of the authors and do not necessarily reflect the views of the funding source. \tf{}'s code is released under the MIT license; each dataset retains its own license.

\bibliography{traceforge}

\clearpage
\appendix

\section{Reading Map, Plan Editor, Evidence View, and Category Rules}
\label{app:screens}

\begin{figure}[!htb]
\centering
\includegraphics[width=\columnwidth]{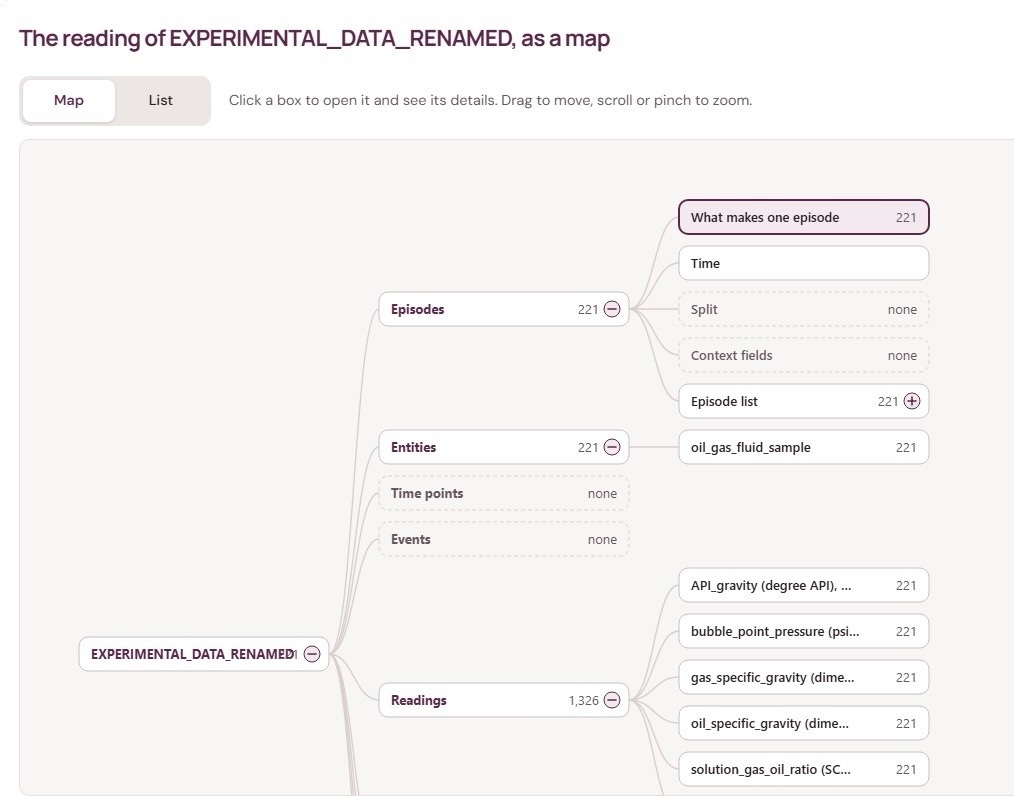}
\caption{Interactive Gate~1 reading map displaying episodes, entities, splits, and extracted readings.}
\label{fig:reading_map}
\end{figure}

\begin{figure}[!htb]
\centering
\includegraphics[width=\columnwidth]{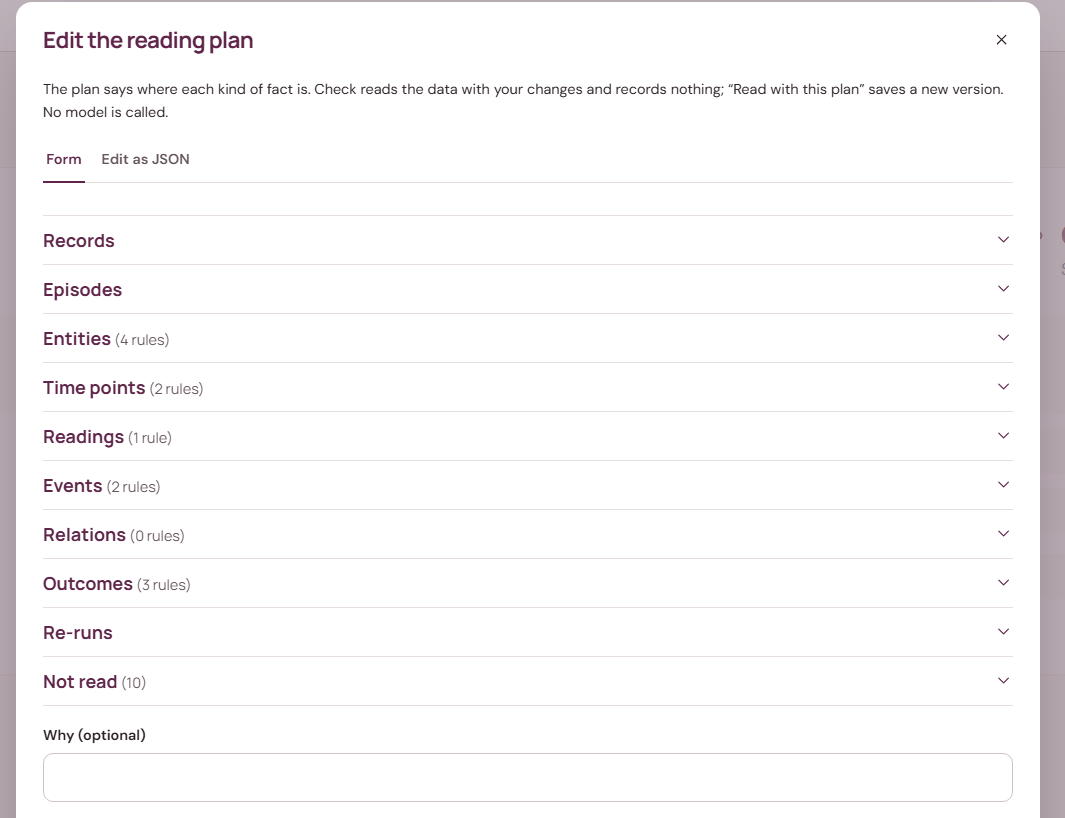}
\caption{Gate~1 \emph{Edit the reading plan} interface supporting form or JSON edits and offline re-checks.}
\label{fig:plan_editor}
\end{figure}

\begin{figure}[!htb]
\centering
\includegraphics[width=\columnwidth]{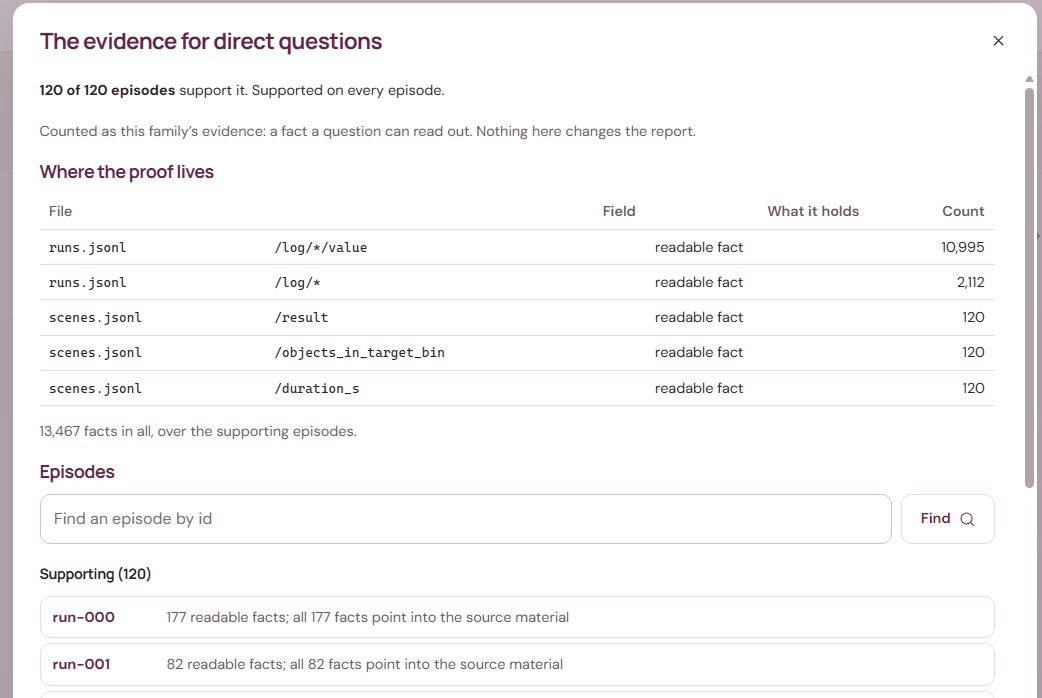}
\caption{Gate~2 evidence view listing source files, field paths, fact counts, and supporting episodes.}
\label{fig:evidence_view}
\end{figure}

Figure~\ref{fig:reading_map} shows the interactive Gate~1 reading map for inspecting extracted episodes, entities, time points, events, and readings before approving a reading. Figures~\ref{fig:plan_editor} and~\ref{fig:evidence_view} pair the \emph{Edit the reading plan} drawer (with \emph{Form} and \emph{Edit as JSON} tabs, rule sections, and non-recording \emph{Check} reads) with the per-category evidence inspector showing exact source files, field paths, fact counts, and per-episode proof counts.

\paragraph{Direct.}
Requires extracted entity, reading, or event facts in the visible episode window. Answers are drawn directly from verified source fields and refused if no target readings or events exist.

\paragraph{Predictive.}
Requires an ordered timeline or single-sequence event chain with a valid cutoff point. Events after the cutoff are sealed and hashed, and the category is refused on branching or unordered event graphs.

\paragraph{Counterfactual.}
Requires a matched re-run (\texttt{variant\_of}) that omits one scheduled intervention under an identical setup. The re-run outcome is sealed before question phrasing, and the category is refused when no matched re-run exists (such as in ChronoCTI).

\paragraph{Explanation.}
Requires paired runs or episodes sharing comparable event schemas for structured contrast. It compares recorded differences without speculative causal claims and is refused when no valid episode pairs exist.

\paragraph{Clarification.}
Requires an underspecified entity or timestamp where at least two valid completions yield distinct answers. Candidate completions are checked against sealed facts and refused if ambiguous completions agree on the answer.

\section{Detailed Evaluation Tables, Gate~1 Edits, and Gate~3 Criteria}
\label{app:reading}

Table~\ref{tab:dataset_summary} summarizes the six evaluated dataset splits and shows how the 330 built questions distribute across domains, alongside the public and private export split.

\begin{table}[!htb]
\centering
\small
\setlength{\tabcolsep}{3.5pt}
\begin{tabular}{@{}llrr@{}}
\toprule
Domain & Dataset & Base Ep. & Built QA \\
\midrule
Physics & examples & 2 & \multirow{3}{*}{40\textsuperscript{*}} \\
 & arm test & 197 & \\
 & matched pairs & 8 & \\
Cyber & ChronoCTI & 94 & 62 \\
Health & simglucose & 30 & 150 \\
Robot & H2 log & 120 & 78 \\
\bottomrule
\end{tabular}
\caption{Evaluated datasets, base episode counts, and built QA items (330 total; \textsuperscript{*}built from the 8 physics matched pairs).}
\label{tab:dataset_summary}
\end{table}

\paragraph{Export split and answer sealing.}
Before generating question text, \tf{} isolates post-cutoff and counterfactual reference answers and records a hash over the held-back state. Exported packages separate the \emph{Public half} (questions, episodes, verification receipts, and datasheet) from the \emph{Private half} (sealed answers, withheld records, and reviewer decisions) so evaluation answers stay separated from released benchmark inputs.

Tables~\ref{tab:bydataset}, \ref{tab:wording}, and~\ref{tab:e2e} report Gate~1 reading accuracy across datasets and models, sensitivity to instruction rewordings, and end-to-end episode description and fact-linking counts.

\begin{table}[!htb]
\centering
\small
\setlength{\tabcolsep}{2.5pt}
\begin{tabular}{@{}lcccc@{}}
\toprule
Dataset & GPT-5.6 & Gemma & Qwen off & Qwen on \\
\midrule
Physics: examples & 12/12/12 & 10/10/12 & 5/5/6 & 2/2/3 \\
Physics: arm test & 0/12/12 & 2/11/12 & 0/5/6 & 1/3/3 \\
Physics: pairs & 0/12/12 & 0/11/12 & 1/3/6 & 1/3/3 \\
ChronoCTI & 10/12/12 & 4/12/12 & 4/6/6 & 2/2/3 \\
simglucose & 12/12/12 & 5/5/12 & 5/5/6 & 3/3/3 \\
H2 log & 7/7/12 & 1/1/12 & 0/0/6 & 0/0/3 \\
\midrule
All & 41/67/72 & 22/50/72 & 15/24/36 & 9/13/18 \\
\bottomrule
\end{tabular}
\caption{Reading runs right as read / right after Gate~1 edits / total runs, broken down by dataset and model.}
\label{tab:bydataset}
\end{table}

\begin{table}[!htb]
\centering
\small
\setlength{\tabcolsep}{4pt}
\begin{tabular}{@{}lcc@{}}
\toprule
Model & Original & Rewordings 1 / 2 / 3 \\
\midrule
GPT-5.6 Sol & 98\% (88/90) & 93\% / 93\% / 100\% \\
Gemma 4 31B & 76\% (68/90) & 83\% / 67\% / 83\% \\
Qwen3.6 27B, off & 50\% (15/30) & 83\% / 57\% / 83\% \\
\bottomrule
\end{tabular}
\caption{Share of right verdicts under original instructions versus three rewordings (30 verdicts per rewording, structure-only access).}
\label{tab:wording}
\end{table}

\begin{table}[!htb]
\centering
\small
\setlength{\tabcolsep}{3pt}
\begin{tabular}{@{}lrrr@{}}
\toprule
 & GPT-5.6 & Gemma & Qwen \\
\midrule
Descriptions accepted (of 70) & 70 & 61 & 60 \\
\quad of which after one repair & 6 & 12 & 19 \\
ChronoCTI facts linked (of 752) & 604 & 664 & 695 \\
\bottomrule
\end{tabular}
\caption{End-to-end runs across 70 episodes per model starting from the hand-written reading (Qwen with reasoning off).}
\label{tab:e2e}
\end{table}

\paragraph{Gate~1 plan edit patterns.}
Across 198 reading runs (153 finished; 87 right as read, rising to 154 after scripted Gate~1 edits), edits resolved recurring schema issues without re-invoking a model: (1)~grouping records into episodes by run or report ID rather than treating individual rows as episodes, (2)~ignoring stored reference answers or ground-truth fields so they are not read as visible outcomes, (3)~retaining timestamps on robot wrist-push interventions (9 runs) so matched re-runs align, (4)~distinguishing asynchronous dose-to-meal links from simultaneous timestamps in \texttt{simglucose} (5 Gemma runs), and (5)~recovering omitted reading time steps (3 runs). Across 17 finished runs with a wrong verdict, every error narrowed or dropped a supported type rather than inventing support for an unsupported one.

\paragraph{Gate~3 audit criteria and error patterns.}
During Gate~3 review across 178 sampled items, domain experts accepted 163 items (91.6\%) and flagged 15 as \emph{Material error}: 8 of 9 Unitree~H2 explanation items reported agreement across 33 readings while displaying only a single re-run reading, 6 of 10 ChronoCTI predictive items had insufficient evidence, wrong reference answers, or misread sources (2 each), and 1 remaining item was rejected. When models acted as Gate~3 judges (judging 168, 114, and 140 of 178 items), 74 of 86 disagreements occurred where a model flagged an error that the expert did not, while 12 occurred where a model passed an expert-rejected item (9 on ChronoCTI).

\paragraph{Instruction wording and reasoning trade-offs.}
Across structure-only reading trials with three instruction rewordings (30 verdicts per rewording), stronger models maintained high verdict agreement without needing extended reasoning chains, whereas smaller or local models varied more across phrasings and benefited substantially when reasoning was enabled. However, enabling reasoning increased per-run latency to 30--40~minutes in our local runs, compared to roughly one minute and a median cost of \$0.46 per run for GPT-5.6~Sol, making fast non-reasoning passes plus targeted Gate~1 edits practical for iterative inspection.

\paragraph{Description verification and ChronoCTI fact linking.}
Before building questions, the optional description checker verifies each sentence against cited facts and recorded order, allowing one repair pass. Because \texttt{simglucose} patient-days span roughly 700 time steps per day and exceed one reply, end-to-end description checks covered 70 episodes per model elsewhere. Across 20 sampled ChronoCTI reports (752 facts), pairwise model overlap was 37--51\%, reflecting multiple valid sentence-to-fact alignments in narrative threat reports.

\end{document}